\pdfoutput=1
\documentclass[letterpaper,journal]{IEEEtran}

\usepackage[T1]{fontenc}
\usepackage{amsmath,amsfonts,amssymb,bm}
\usepackage{microtype}
\SetExpansion[context=bib,stretch=25,shrink=0]{encoding=*}{}
\usepackage{graphicx}
\usepackage{booktabs}
\usepackage{multirow}
\usepackage{array}
\usepackage{xcolor}
\usepackage{colortbl}
\usepackage[caption=false,font=footnotesize,labelfont=sf,textfont=sf]{subfig}
\usepackage{textcomp}
\usepackage{url}
\usepackage{cite}
\usepackage{pifont}
\usepackage{xspace}
\usepackage[colorlinks=true,linkcolor=blue!60!black,citecolor=blue!60!black,urlcolor=blue!60!black]{hyperref}

\newcommand{\method}{ZPressor++\xspace}
\newcommand{\prelim}{ZPressor\xspace}
\newcommand{\boldstart}[1]{\vspace{3pt plus 1.5pt minus 1pt}\noindent\textbf{#1}}

\newcommand{\oom}{\textcolor{gray}{\scriptsize OOM}\xspace}

\makeatletter
\long\def\@makecaption#1#2{%
\ifx\@captype\@IEEEtablestring%

\footnotesize\bgroup\par\noindent
\setbox\@tempboxa\hbox{\normalfont\footnotesize #1:\nobreakspace #2}%
\ifdim \wd\@tempboxa >\hsize%
\setbox\@tempboxa\hbox{\normalfont\footnotesize #1:\nobreakspace}%
\parbox[t]{\hsize}{\@IEEEtabletopskipstrut\normalfont\footnotesize\noindent\unhbox\@tempboxa#2}%
\else%
\hbox to\hsize{\@IEEEtabletopskipstrut\normalfont\footnotesize\hfil\box\@tempboxa\hfil}%
\fi
\par\addvspace{0.25\baselineskip}\egroup%
\@IEEEtablecaptionsepspace
\else
\@IEEEfigurecaptionsepspace
\setbox\@tempboxa\hbox{\normalfont\footnotesize {#1.}\nobreakspace\nobreakspace #2}%
\ifdim \wd\@tempboxa >\hsize%
\setbox\@tempboxa\hbox{\normalfont\footnotesize {#1.}\nobreakspace\nobreakspace}%
\parbox[t]{\hsize}{\normalfont\footnotesize\noindent\unhbox\@tempboxa#2}%
\else%
\ifCLASSOPTIONconference \hbox to\hsize{\normalfont\footnotesize\hfil\box\@tempboxa\hfil}%
\else \hbox to\hsize{\normalfont\footnotesize\box\@tempboxa\hfil}%
\fi\fi\fi}
\newcommand{\IEEEcaptionof}[1]{\def\@captype{#1}\caption}
\makeatother

\begin{document}

\title{ZPressor++: Adaptive Bottleneck-Aware Compression for Scalable Feed-Forward NVS}

\author{Weijie Wang$^*$, Donny Y. Chen, Zeyu Zhang, Duochao Shi, Akide Liu, Biao Wu,\\ Jianfei Cai, \IEEEmembership{Fellow, IEEE}, and Bohan Zhuang%
\thanks{Weijie Wang, Duochao Shi, and Bohan Zhuang are with Zhejiang University, Hangzhou, China.}%
\thanks{Donny Y. Chen, Akide Liu, and Jianfei Cai are with Monash University, Melbourne, Australia.}%
\thanks{Zeyu Zhang is with the University of California, Berkeley, CA, USA.}%
\thanks{Biao Wu is with the University of Technology Sydney, Sydney, Australia.}%
\thanks{$^*$Corresponding author: Weijie Wang (e-mail: wangweijie@zju.edu.cn).}%
\thanks{A preliminary version of this work was presented at NeurIPS 2025 as ZPressor~\cite{wang2025zpressor}.}}

\IEEEaftertitletext{%
  \vspace{-1.85\baselineskip}%
  {\centering
   \includegraphics[width=\textwidth]{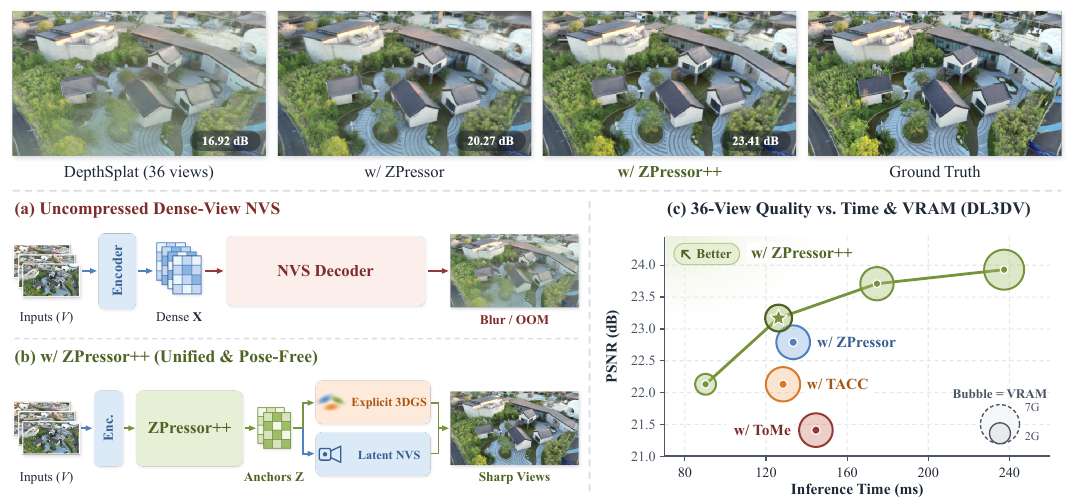}%
   \IEEEcaptionof{figure}{\textbf{Overview of \method across explicit 3DGS and latent NVS.} Top compares 36-view outdoor DL3DV-10K~\cite{ling2024dl3dv} rendering on DepthSplat~\cite{xu2025depthsplat} against uncompressed inference, \prelim~\cite{wang2025zpressor}, and ground truth, eliminating dense-view floater fog and smeared occlusions while reducing peak memory. In (a) and (b), inserting our unified, pose-free \method module between encoder and decoder compresses dense inputs into compact global anchors $\mathbf{Z}$ for both explicit 3DGS and latent NVS backbones. In (c), plotting 36-view DepthSplat PSNR against inference time with bubble area encoding peak VRAM shows that one \method checkpoint scales smoothly from four to ten anchors and outperforms \prelim~\cite{wang2025zpressor}, TACC~\cite{fan2026tacc}, and ToMe~\cite{bolya2023tome} in fidelity, speed, and memory at the six-anchor star, whereas uncompressed DepthSplat exceeds single-GPU memory.}%
   \label{fig:teaser}\par}%
  \vspace{0.35\baselineskip}%
}

\maketitle

\begin{abstract}
Feed-forward novel view synthesis (NVS) generally follows two paradigms: explicit 3D Gaussian Splatting (3DGS) and latent NVS transformers. Although effective under sparse inputs, both degrade sharply as view density grows. Pixel-aligned 3DGS predicts redundant per-pixel primitives that amplify minor cross-view depth errors into double surfaces, floaters, and out-of-memory failures, whereas dense self-attention in latent NVS suffers quadratic slowdown and attention dilution. Existing compression strategies either rely on fixed anchor budgets and clean camera poses or rebuild target-aware merge trees for each query camera, limiting adaptability to varying scene coverage and pose noise while preventing reusable global 3DGS construction. To address these limitations, we present ZPressor++, a pose-free and query-agnostic view compression framework applicable to both explicit 3DGS and latent NVS. Operating solely on encoded visual features, ZPressor++ constructs a multi-scale spherical RBF similarity matrix and determines the required anchor count from its exponential spectral entropy. Using the same kernel, it selects anchors via deterministic maximum coverage and links each anchor to a bounded overlapping neighborhood of visually similar support views. Cross-view features are then fused with log-affinity attention bias through compression-ratio-conditioned AdaLN-Zero blocks and a zero-initialized residual gate. Across six explicit 3DGS and latent NVS backbones on DL3DV-10K, RealEstate10K, and zero-shot ACID up to 120 input views, a single checkpoint per backbone eliminates memory exhaustion and adapts anchor capacity automatically without retuning. It also substantially accelerates dense latent NVS rendering while consistently improving reconstruction fidelity. Video results, code, and pretrained checkpoints are available at \url{https://lhmd.top/zpressorpp/}.
\end{abstract}


\section{Introduction}
\label{sec:intro}

\IEEEPARstart{S}{ynthesizing} photorealistic novel views from multi-view images is a core problem in augmented reality, robotics, world modeling~\cite{wang2026worldr1}, and 3D content creation. While Neural Radiance Fields (NeRF)~\cite{mildenhall2020nerf} and 3D Gaussian Splatting (3DGS)~\cite{kerbl20233dgs} achieve high rendering quality, their reliance on per-scene optimization limits interactive and large-scale use. Feed-forward NVS~\cite{wang2026ff3dsurvey} avoids per-scene fitting by predicting a 3D scene representation or target image in a single forward pass. Current feed-forward methods broadly fall into two paradigms. Explicit 3DGS models~\cite{charatan2024pixelsplat,chen2024mvsplat,xu2025depthsplat,wang2024freesplat,wang2026freesplatpp} regress pixel-aligned 3D Gaussians for real-time rasterization, whereas latent NVS transformers~\cite{jin2025lvsm,wang2025clift,szymanowicz2026lagernvs} attend directly over multi-view scene tokens to synthesize arbitrary target views.

Although effective on sparse inputs, both paradigms struggle when scaled to dense multi-view captures~\cite{ling2024dl3dv,zhou2018re10k}. In pixel-aligned 3DGS, the number of predicted Gaussians and the associated memory footprint grow linearly with the input pixel count, often triggering out-of-memory (OOM) failures on dense scenes. Even before memory is exhausted, minor per-view depth errors across heavily overlapping frustums accumulate into layered surfaces and floating artifacts. In latent NVS transformers, joint self-attention over all spatial tokens incurs quadratic complexity and dilutes attention across redundant views once the input count exceeds typical training settings, degrading both inference speed and geometric fidelity~\cite{jin2025lvsm,park2026divvggt}.

Prior compression approaches address this bottleneck only partially. Generic token reduction methods such as ToMe~\cite{bolya2023tome} and DivPrune~\cite{alvar2025divprune} merge or prune patches solely by appearance similarity, breaking the regular spatial token layout and cross-view correspondences expected by 3D decoders. Target-aware compressors such as TACC~\cite{fan2026tacc} accelerate frozen latent NVS models by organizing each source view into a binary carrier tree. However, tying readout to each target camera prevents building a single persistent 3DGS scene and incurs repeated target-dependent selection. In addition, compressing views through independent trees performs no cross-view feature fusion, while building and caching the auxiliary hierarchy adds substantial latency and memory overhead before net speedups appear.

In our preliminary work, \prelim~\cite{wang2025zpressor}, we approached dense-view overload from the Information Bottleneck (IB) perspective~\cite{tishby2000ib}, compressing redundant support views into a compact set of anchor views through cross-attention. Although effective for explicit 3DGS backbones, extending this design to diverse scene spans, flexible runtime budgets, and dense latent NVS transformers reveals three main limitations. First, fixing a static integer anchor budget ignores variations in scene coverage, over-allocating anchors on narrow, high-overlap sequences while under-allocating on wide trajectories, and training for a single budget degrades rapidly when the inference budget changes. Second, anchors are chosen by random-start Euclidean farthest-point sampling (FPS)~\cite{eldar1997fps} over 3D camera centers, and views are assigned via disjoint nearest-camera (Voronoi) partitions. This pose-only rule ignores viewing direction and frustum overlap, fails on unposed or noisy inputs, and prevents boundary frames from informing adjacent anchors. Third, unconstrained fusion blocks shift compressed token distributions away from the feature manifold expected by frozen pretrained latent NVS decoders, degrading reconstruction quality when backbone weights remain fixed.

To overcome these limitations, we propose \method, a pose-free and query-agnostic compression module built on the view-compression interface of \prelim, as illustrated in Fig.~\ref{fig:teaser}. Applicable to both explicit 3DGS and latent NVS without target-pose conditioning or auxiliary carrier trees, \method combines four core designs. First, it builds a scale-invariant visual similarity matrix directly from encoded features using a multi-scale spherical Gaussian RBF kernel and infers the scene anchor count from its exponential spectral entropy~\cite{roy2007erank}. Adding redundant views along a fixed path naturally saturates this estimate, whereas wider scene coverage broadens the eigenspectrum and automatically expands the anchor budget. Second, using the same similarity matrix, \method selects anchors deterministically via medoid-initialized maximum coverage and assigns each anchor a bounded overlapping support neighborhood weighted by an additive log-affinity attention bias. Third, every fusion block is conditioned on the runtime compression ratio via AdaLN-Zero modulation~\cite{peebles2023dit}, allowing a single checkpoint per backbone to operate across varying anchor budgets without retraining. Fourth, each anchor is updated through a zero-initialized residual gate around its raw input tokens, keeping compressed features aligned with frozen latent NVS decoders while supporting end-to-end training of explicit 3DGS backbones.

In summary, this work makes three main contributions. First, we formulate dense multi-view scaling for feed-forward NVS from an Information Bottleneck perspective and present \method, a unified, pose-free, and query-agnostic view compression framework applicable to both explicit 3DGS and latent NVS backbones without per-target tree construction. Second, we replace static anchor budgets and pose-based hard clustering with pose-free spectral-entropy capacity sizing, deterministic maximum-coverage anchors, and bounded overlapping visual support fusion. Pairing these with compression-ratio-conditioned AdaLN-Zero blocks and zero-initialized residual gating enables a single checkpoint per backbone to adapt elastically across runtime budgets while keeping frozen decoders aligned. Third, we conduct a unified evaluation across six explicit 3DGS and latent NVS backbones on DL3DV-10K~\cite{ling2024dl3dv}, RealEstate10K~\cite{zhou2018re10k}, and zero-shot ACID~\cite{liu2021acid} up to 120 views. Across these benchmarks, \method prevents dense-view memory exhaustion, remains invariant to pose noise, substantially accelerates dense latent NVS rendering, and consistently improves reconstruction quality over prior compressors.

\section{Related Work}
\label{sec:related_work}

\subsection{Feed-Forward 3DGS and Dense-View Reconstruction}
Early image-based rendering relied on view interpolation~\cite{chen1993view}, before per-scene neural optimization advanced novel view synthesis through NeRF~\cite{mildenhall2020nerf}, multi-resolution hash encodings~\cite{muller2022instant}, and 3D Gaussian Splatting~\cite{kerbl20233dgs}. Subsequent per-scene 3DGS works further introduced planar surfels~\cite{huang20242dgs}, anchored scaffolds~\cite{lu2024scaffold}, and post-hoc Gaussian pruning or entropy coding~\cite{fan2024lightgaussian,chen2024hac}. To avoid slow per-scene optimization, feed-forward 3DGS methods~\cite{wang2026ff3dsurvey} predict Gaussian primitives directly from sparse views in a single forward pass using epipolar geometry, plane-sweep cost volumes, variational autoencoding, multi-scale transformers, or monocular depth priors~\cite{charatan2024pixelsplat,chen2024mvsplat,chen2024mvsplat360,wewer2024latentsplat,liu2024mvsgaussian,fei2024pixelgaussian,xu2025depthsplat}. Recent work such as PM-Loss~\cite{shi2026pmloss} further regularizes depth-unprojected Gaussians via pretrained pointmap priors. Scaling pixel-aligned 3DGS to dense inputs causes linear primitive growth and overlapping-frustum floaters, prompting dedicated architectures based on recurrent 2D fusion in FreeSplat and FreeSplat++~\cite{wang2024freesplat,wang2026freesplatpp}, graph pooling~\cite{zhang2024ggn}, long-sequence or streaming aggregation~\cite{ziwen2024longlrm,li2025streamgs}, and voxel-aligned 3D fusion in VolSplat~\cite{wang2026volsplat}. Meanwhile, visual geometry foundation models~\cite{wang2024dust3r,leroy2024mast3r,yang2025fast3r,wang2025vggt} have enabled pose-free splatting without calibrated cameras~\cite{ye2025noposplat,min2024epipolarfree,kang2025selfsplat,jiang2025anysplat}, and TriSplat~\cite{wang2026trisplat} predicts pose-free oriented triangles for mesh reconstruction. However, sequential 2D fusion depends on view ordering, post-unprojection merging still pays the full encoding cost for every input view, and specialized backbones cannot be applied to existing pretrained models. Instead of proposing another specialized 3DGS architecture, \method operates upstream as a lightweight view compressor that reduces multi-view redundancy before depth estimation and Gaussian decoding.

\subsection{Geometry-Free and Latent Novel View Synthesis}
Before feed-forward 3DGS, generalizable neural radiance fields predicted radiance fields directly by projecting 3D points sampled along target rays onto source image features~\cite{yu2021pixelnerf,wang2021ibrnet,chen2021mvsnerf}, with later works adding occlusion reasoning, multi-scale geometry cascades, correspondence matching, and epipolar attention~\cite{liu2022neuray,xu2024murf,chen2025matchnerf,varma2023gnt}. However, volumetric ray marching across dozens of source views remains slow, especially under wide baselines. Generative sparse-view and world-modeling methods instead combine multi-view diffusion, video diffusion, or autoregressive models with 3DGS to hallucinate unseen regions or generate dynamic scenes, such as ReconFusion~\cite{wu2024reconfusion}, CAT3D~\cite{gao2024cat3d}, DriveGen3D~\cite{wang2026drivegen3d}, and UniGaussianGPT~\cite{xie2026unigaussiangpt}. In contrast, our focus is on fast, faithful reconstruction from dense multi-view observations. A complementary geometry-free line renders target rays directly from set-latent scene representations~\cite{sitzmann2019srn,sajjadi2022srt}, which has been scaled up in Large Reconstruction Models~\cite{hong2024lrm,zhang2024gslrm,tang2024lgm} and extended to persistent latent spatial tokens for video world models~\cite{wang2026lsm}. More recently, latent NVS transformers dispense with explicit 3D primitives altogether, including LVSM~\cite{jin2025lvsm}, self-supervised RayZer~\cite{jiang2025rayzer}, Efficient-LVSM~\cite{jia2026efficientlvsm}, compressive light-field tokens in CLiFT~\cite{wang2025clift}, VGGT-based~\cite{wang2025vggt} LagerNVS~\cite{szymanowicz2026lagernvs}, and projective-conditioning variants~\cite{kwak2026renov}. Although joint self-attention performs well on sparse inputs, attending over all spatial tokens incurs quadratic decoding cost and attention dilution once inputs scale to 60 to 120 views. \method supports both paradigms by compressing the multi-view tokens once per scene into compact global anchor grids usable by both frozen latent renderers and explicit 3DGS decoders.

\subsection{Token Compression and Adaptive Bottlenecks}
Visual token compression in Vision Transformers and multimodal models has been explored via dynamic patch pruning~\cite{rao2021dynamicvit,chen2024fastv,alvar2025divprune}, token merging~\cite{bolya2023tome}, and fixed-slot cross-attention resamplers~\cite{lee2019settransformer,jaegle2021perceiver,li2023blip2}. However, unstructured patch dropping breaks the regular 2D spatial grids and epipolar correspondences expected by pretrained 3D decoders, while fixed-slot resamplers do not adjust to scene-dependent viewpoint diversity. In multi-view 3D transformers, FastVGGT~\cite{shen2026fastvggt}, Co-Me~\cite{chen2026come}, and view partitioning~\cite{park2026divvggt} accelerate 3D point estimation. For dense NVS, CLiFT~\cite{wang2025clift} ties token compression to a dedicated architecture, whereas TACC~\cite{fan2026tacc} builds per-view target-conditioned carrier trees without cross-view fusion. This target-dependent design prevents reusable 3DGS scene construction and incurs 3.1 to 4.7\,s of reported tree construction with a 5.4-fold cache expansion~\cite{fan2026tacc}. Building on the Information Bottleneck principle~\cite{tishby2000ib,alemi2017vib,dai2018vib,federici2020mvib,zhang2024mvib} and mutual-information view selection~\cite{xie2025gaussmi}, our prior work \prelim~\cite{wang2025zpressor} introduced query-agnostic cross-view anchor compression that preserves native spatial grids. However, it still relies on a fixed integer anchor budget and random-start pose-based farthest-point sampling~\cite{eldar1997fps} with disjoint clusters, and causes feature drift on frozen latent renderers. Related tools from spectral analysis and adaptive conditioning include effective rank~\cite{roy2007erank} and kernel diversity~\cite{kulesza2012dpp} for measuring intrinsic dimensionality and spread, as well as affine or AdaLN-Zero modulation~\cite{perez2018film,peebles2023dit} and variable-budget representation learning~\cite{rippel2014nested,kusupati2022matryoshka,liu2025flexgs,yan2025elastictok,bachmann2025flextok} for elastic single-checkpoint inference. \method brings spectral-entropy sizing, visual-affinity overlapping fusion, ratio-conditioned AdaLN-Zero blocks, and zero-initialized residual gating together in a single pose-free module that adapts across both scene coverage and runtime budgets.

\section{Methodology}
\label{sec:method}

\subsection{Problem Formulation and Overview}
\label{sec:method_prelim}

\begin{figure*}[!t]
\centering
\includegraphics[width=\textwidth]{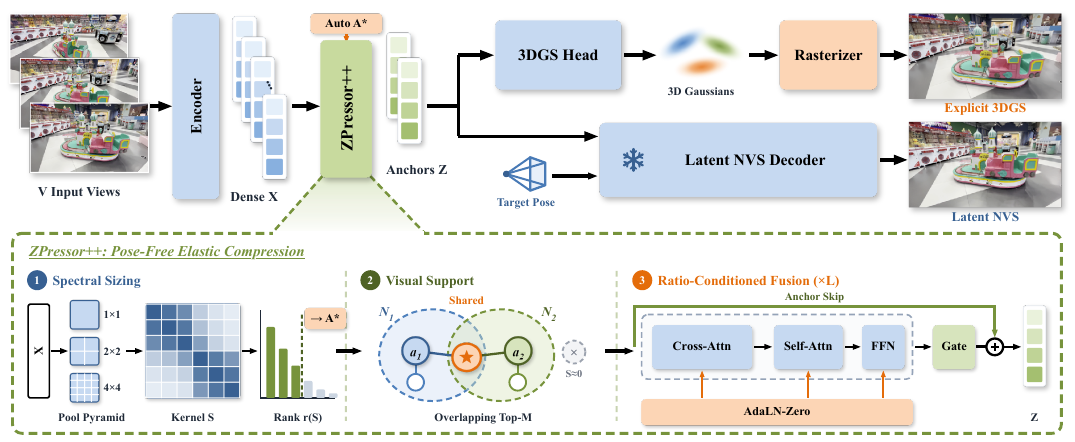}
\caption{\textbf{Architecture of \method.} Top row shows the plug-and-play interface between the backbone encoder and decoder, compressing $V$ spatial view grids $\mathbf{X}$ into $A^*$ global anchors $\mathbf{Z}$ for either an explicit 3DGS head or a frozen latent NVS decoder. Bottom callout expands the internal stages from left to right. Multi-scale descriptors first form a pose-free spherical RBF kernel $\mathbf{S}$ and spectral-entropy capacity $A^*$, followed by deterministic maximum-coverage anchor selection with overlapping top-$M$ neighborhoods $\mathcal{N}_k$. Finally, $L$ ratio-conditioned AdaLN-Zero~\cite{peebles2023dit} blocks with log-affinity cross-attention and a zero-initialized raw anchor skip produce $\mathbf{Z}$.}
\label{fig:pipeline}
\end{figure*}

Given $V$ input context images $\{I_i\}_{i=1}^V$ of resolution $H \times W$ and optional camera parameters, a feed-forward NVS encoder extracts per-view spatial feature tokens $\mathbf{X}_i \in \mathbb{R}^{P \times C}$, where $P$ denotes the number of spatial tokens per view and $C$ is the channel dimension. Stacking all views produces the scene feature tensor $\mathbf{X} \in \mathbb{R}^{V \times P \times C}$. Downstream decoders consume this representation in one of two ways. Explicit 3DGS models~\cite{charatan2024pixelsplat,chen2024mvsplat,xu2025depthsplat} decode a single global set of 3D Gaussians that can be rasterized from arbitrary viewpoints, whereas latent NVS models~\cite{jin2025lvsm,wang2025clift,szymanowicz2026lagernvs} attend across scene tokens conditioned on target camera rays to render each novel view directly.

As input captures grow dense, neighboring views observe largely the same scene regions, creating substantial visual redundancy. Following the Information Bottleneck principle~\cite{tishby2000ib,wang2025zpressor}, a query-agnostic compressor maps $\mathbf{X}$ once per scene to a compact anchor representation $\mathbf{Z} \in \mathbb{R}^{A^* \times P \times C}$ with $A^* \le V$ anchor views by minimizing
\begin{equation}
\min_{\mathbf{Z}}\; \beta\, \mathcal{I}(\mathbf{X}; \mathbf{Z}) - \mathcal{I}(\mathbf{Z}; \mathbf{Y}),
\label{eq:ib_obj}
\end{equation}
where $\mathcal{I}(\cdot; \cdot)$ denotes mutual information, $\mathbf{Y}$ represents the downstream synthesis target, namely the global 3DGS scene or rendered novel views, and $\beta \ge 0$ governs the trade-off between compression and reconstruction fidelity. Our prior method \prelim~\cite{wang2025zpressor} fixed the bottleneck to a static integer anchor count $A$, which cannot accommodate both narrow and wide trajectories or adapt to changing runtime budgets.

Figure~\ref{fig:pipeline} summarizes our four-stage pipeline. Concretely, adaptive capacity $A^*$ (Section~\ref{sec:method_sizing}), bounded support neighborhoods (Section~\ref{sec:method_selection}), and the variational KL term in Eq.~(\ref{eq:loss}) regulate $\mathcal{I}(\mathbf{X}; \mathbf{Z})$, whereas overlapping fusion (Section~\ref{sec:method_fusion}) and rendering supervision maximize $\mathcal{I}(\mathbf{Z}; \mathbf{Y})$. Given $\mathbf{X}$, \method estimates $A^*$ from a pose-free visual similarity kernel, selects $A^*$ anchors with overlapping support neighborhoods, and fuses them through ratio-conditioned gated residual blocks trained as one elastic checkpoint per backbone across varying budgets (Section~\ref{sec:method_train}).

\subsection{Pose-Free Visual Similarity and Spectral-Entropy Sizing}
\label{sec:method_sizing}

Estimating scene capacity from camera poses is fragile. Reconstructed camera trajectories carry an arbitrary global scale, so narrow and wide captures become indistinguishable after coordinate normalization, unposed models provide no extrinsics at all, and pose estimation noise corrupts geometric clustering. Measuring affinity directly in visual feature space avoids all three issues because overlapping viewpoints yield correlated spatial features regardless of coordinate scale or camera calibration noise.

For each view $i$, we pool its feature grid $\mathbf{X}_i$ onto a three-level spatial pyramid ($1 \times 1$, $2 \times 2$, and $4 \times 4$) and $\ell_2$-normalize each flattened grid into a unit vector $\mathbf{u}_i^{(s)}$. Because pretrained CNN and ViT representations often concentrate in a narrow angular cone~\cite{liang2022mind,ethayarajh2019contextual}, raw cosine similarity compresses pairwise affinities into a tight interval and hides viewpoint differences. We therefore construct a multi-scale spherical Gaussian RBF similarity matrix $\mathbf{S} \in \mathbb{R}^{V \times V}$ with entries
\begin{equation}
S_{ij} = \frac{1}{3} \sum_{s \in \{1, 2, 4\}} \exp\!\bigl(-\eta\,(1 - \mathbf{u}_i^{(s)\top} \mathbf{u}_j^{(s)})\bigr),
\label{eq:kernel}
\end{equation}
where $\eta > 0$ is a fixed encoder-family sharpness parameter. Since every $\mathbf{u}_i^{(s)}$ has unit norm ($\|\mathbf{u}_i^{(s)}\|_2 = 1$), $\frac{1}{2}\|\mathbf{u}_i^{(s)} - \mathbf{u}_j^{(s)}\|_2^2 = 1 - \mathbf{u}_i^{(s)\top} \mathbf{u}_j^{(s)}$, so each pyramid level forms a valid Gaussian RBF kernel on the unit sphere. The coarsest global level captures translation-invariant scene overlap, while the finer spatial levels preserve structural layout and distinguish opposite-facing viewpoints that share similar global appearance statistics.

Let $\lambda_1, \dots, \lambda_V$ denote the eigenvalues of $\mathbf{S}$. Because every diagonal entry of $\mathbf{S}$ equals one, the eigenvalues sum to $V$, giving the normalized distribution $\tilde{\lambda}_m = \lambda_m / V$. We quantify the intrinsic dimensionality of the input view set via exponential spectral entropy, also known as effective rank~\cite{roy2007erank}, and map it to the adaptive anchor count $A^*$ according to
\begin{equation}
\begin{aligned}
r(\mathbf{S}) &= \exp\!\left(-\sum_{m=1}^V \tilde{\lambda}_m \log \tilde{\lambda}_m\right), \\
A^* &= \mathrm{clip}\bigl(\mathrm{round}(\gamma\, r(\mathbf{S})),\, A_{\min},\, A_{\max}\bigr),
\end{aligned}
\label{eq:erank}
\end{equation}
where $0 \log 0 = 0$ by convention, $\gamma > 0$ is a calibration factor accounting for differences in feature spread between CNN and ViT encoders, and $[A_{\min}, A_{\max}]$ specifies optional memory bounds with $A_{\max} \le V$. Both $\eta$ and $\gamma$ are fixed per encoder family without per-dataset or per-scene tuning (Section~\ref{sec:setup}).

\begin{figure}[!t]
\centering
\includegraphics[width=\columnwidth]{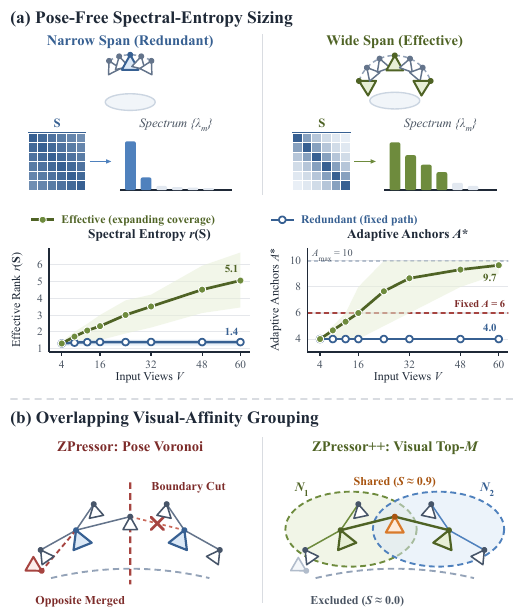}
\caption{\textbf{Adaptive capacity sizing and overlapping visual-affinity grouping.} (a) Top: spectral entropy~\cite{roy2007erank} concentrates on narrow spans and broadens on wide spans. Bottom: empirical $r(\mathbf{S})$ and $A^*$ vs.\ $V$ on DL3DV-10K~\cite{ling2024dl3dv} from the same four views; redundant frames along a fixed path saturate $r(\mathbf{S})$ and lock $A^*$, whereas expanding coverage grows both toward $A_{\max}$, avoiding the over- and under-allocation of fixed $A$ in \prelim~\cite{wang2025zpressor}. (b) Unlike the hard Euclidean Voronoi splits of \prelim that cut off boundary views and merge opposite-facing cameras, overlapping neighborhoods $\mathcal{N}_k$ share boundary views while rejecting opposite-facing frames.}
\label{fig:mechanism}
\end{figure}

By Bochner's theorem~\cite{rudin1962fourier}, averaging unit-sphere Gaussian RBF kernels yields a symmetric positive semi-definite matrix $\mathbf{S}$ with unit diagonal, nonnegative eigenvalues, and well-defined $r(\mathbf{S}) \in [1, V]$. Adding redundant frames along a fixed camera path leaves the normalized spectrum nearly unchanged, so $r(\mathbf{S})$ saturates naturally as $V$ grows, whereas widening scene coverage broadens the eigenvalue distribution and expands $A^*$ automatically (Fig.~\ref{fig:mechanism}(a)). Because $\mathbf{S}$ is only $V \times V$, kernel construction and eigendecomposition take less than a millisecond on a single GPU for dense captures up to $V = 120$; for much larger view counts (e.g., thousands of frames), the $O(V^3)$ eigendecomposition can be avoided via low-rank approximations (e.g., Nystr\"om sampling) or streaming updates.

\subsection{Anchor Selection and Overlapping Support Neighborhoods}
\label{sec:method_selection}

Rather than performing random-start Euclidean FPS~\cite{eldar1997fps} over 3D camera centers as in \prelim~\cite{wang2025zpressor}, \method selects anchors deterministically in visual-similarity space. Starting from the most central view $a_1$ with the highest total similarity to all other views, it greedily adds each subsequent anchor to $\mathcal{A}_k = \{a_1, \dots, a_k\}$ by choosing the remaining view least similar to the selected set via
\begin{equation}
a_{k+1} = \mathop{\mathrm{arg\,min}}_{j \notin \mathcal{A}_k}\;\max_{a \in \mathcal{A}_k} S_{ja}, \qquad k = 1, \dots, A^* - 1.
\label{eq:anchor_select}
\end{equation}
Here, $\max_{a \in \mathcal{A}_k} S_{ja}$ measures how well candidate view $j$ is already covered by its most similar selected anchor. This greedy maximum-coverage rule partitions the input indices into the anchor set $\mathcal{A} = \{a_1, \dots, a_{A^*}\}$ and the remaining support set $\mathcal{U} = \{1, \dots, V\} \setminus \mathcal{A}$ purely from visual affinity.

In disjoint one-to-one Voronoi clustering, each support view contributes to only a single anchor, so neighboring anchors cannot share boundary views that overlap multiple regions. To preserve cross-boundary visibility while keeping fusion compute bounded, \method assigns each anchor $a_k$ an overlapping support neighborhood $\mathcal{N}_k$ consisting of its $M$ most similar views in $\mathcal{U}$ ranked by $S_{a_k, j}$, where $M = \min(|\mathcal{U}|, \lceil 2 V / A^* \rceil, M_{\max})$ with a fixed cap $M_{\max}$. Boundary frames therefore inform every anchor they visually overlap, whereas visually disjoint or opposite-facing views with low affinity are excluded automatically (Fig.~\ref{fig:mechanism}(b)). Capping each neighborhood at $M_{\max}$ further keeps fusion cost independent of $V$ even under ultra-dense captures. Unlike end-to-end latent bottlenecks such as encoder-decoder LVSM~\cite{jin2025lvsm} that compress views into fixed abstract 1D tokens requiring a retrained decoder, or autoencoding bottlenecks that reconstruct all $V$ view features $\mathbf{X}_i$ without reducing downstream $O(V)$ decoding cost, explicit visual anchor selection preserves native per-view 2D spatial grids and camera alignment for both pixel-aligned 3DGS and frozen latent NVS decoders.

\subsection{Elastic Ratio-Conditioned Fusion and Residual Gating}
\label{sec:method_fusion}

Each anchor $\mathbf{X}_{a_k}$ aggregates information from its support neighborhood $\mathbf{X}_{\mathcal{N}_k} = \{\mathbf{X}_j\}_{j \in \mathcal{N}_k}$ through a stack of $L$ Pre-LN Transformer blocks, each composed of anchor-to-support cross-attention, anchor self-attention, and a GELU MLP. All blocks operate at the native channel width $C$ and spatial grid $P$ of the host backbone without channel bottlenecking or spatial downsampling.

\begin{table*}[!t]
\centering
\caption{\textbf{Quantitative comparisons on DL3DV-10K~\cite{ling2024dl3dv}.} DL3DV-trained backbones are evaluated in-domain across explicit 3DGS and latent NVS under increasing source view counts, comparing fixed-budget baselines at their default per-backbone budgets against pose-free adaptive \method from one checkpoint per backbone. Best entries are \textbf{bold} and second-best \underline{underlined}.}
\label{tab:main_dl3dv}
{\footnotesize\setlength{\tabcolsep}{11.0pt}\renewcommand{\arraystretch}{1.00}
\begin{tabular}{lccccccccc}
\toprule
\multirow{2}{*}{Method} & \multicolumn{3}{c}{Moderate} & \multicolumn{3}{c}{Dense} & \multicolumn{3}{c}{Ultra-Dense} \\
\cmidrule(lr){2-4}\cmidrule(lr){5-7}\cmidrule(lr){8-10}
 & PSNR$\uparrow$ & SSIM$\uparrow$ & LPIPS$\downarrow$ & PSNR$\uparrow$ & SSIM$\uparrow$ & LPIPS$\downarrow$ & PSNR$\uparrow$ & SSIM$\uparrow$ & LPIPS$\downarrow$ \\
\midrule
\multicolumn{10}{l}{\textit{DepthSplat~\cite{xu2025depthsplat} (Explicit 3DGS, 16 / 24 / 36 Views)}} \\
Base & 21.68 & 0.719 & 0.218 & \oom & \oom & \oom & \oom & \oom & \oom \\
w/ ToMe~\cite{bolya2023tome} & 21.63 & 0.686 & 0.244 & 21.40 & 0.673 & 0.255 & 21.41 & 0.669 & 0.256 \\
w/ TACC~\cite{fan2026tacc} & 22.08 & 0.707 & 0.229 & 22.28 & 0.708 & 0.227 & 22.13 & 0.700 & 0.229 \\
\rowcolor{gray!5}\textbf{w/ \prelim~\cite{wang2025zpressor}} & \underline{22.52} & \underline{0.728} & \underline{0.214} & \underline{22.84} & \underline{0.746} & \underline{0.203} & \underline{22.79} & \underline{0.743} & \underline{0.204} \\
\rowcolor{gray!12}\textbf{w/ \method} & \textbf{23.38} & \textbf{0.768} & \textbf{0.185} & \textbf{23.57} & \textbf{0.772} & \textbf{0.182} & \textbf{23.59} & \textbf{0.773} & \textbf{0.181} \\
\midrule
\multicolumn{10}{l}{\textit{CLiFT~\cite{wang2025clift} (Latent NVS, 24 / 48 / 80 Views)}} \\
Full-Context & \underline{21.67} & \underline{0.614} & 0.321 & \underline{20.18} & \underline{0.553} & \underline{0.380} & \underline{19.50} & \underline{0.524} & 0.401 \\
w/ ToMe~\cite{bolya2023tome} & 20.90 & 0.575 & 0.374 & 18.64 & 0.489 & 0.477 & 18.11 & 0.458 & 0.512 \\
w/ TACC~\cite{fan2026tacc} & 20.98 & 0.589 & \underline{0.287} & 17.58 & 0.399 & 0.451 & 16.52 & 0.359 & 0.521 \\
\rowcolor{gray!5}\textbf{w/ \prelim~\cite{wang2025zpressor}} & 20.90 & 0.587 & 0.305 & 18.77 & 0.510 & 0.381 & 18.75 & 0.495 & \underline{0.388} \\
\rowcolor{gray!12}\textbf{w/ \method} & \textbf{22.11} & \textbf{0.636} & \textbf{0.251} & \textbf{20.74} & \textbf{0.586} & \textbf{0.302} & \textbf{19.90} & \textbf{0.537} & \textbf{0.339} \\
\midrule
\multicolumn{10}{l}{\textit{LagerNVS~\cite{szymanowicz2026lagernvs} (Latent NVS, 24 / 48 / 80 Views)}} \\
Full-Context & 19.44 & 0.518 & 0.258 & 19.11 & 0.499 & 0.283 & 18.70 & 0.489 & 0.299 \\
w/ ToMe~\cite{bolya2023tome} & 19.18 & 0.488 & 0.326 & 18.23 & 0.441 & 0.398 & 17.81 & 0.424 & 0.428 \\
w/ TACC~\cite{fan2026tacc} & \textbf{25.77} & \underline{0.795} & \textbf{0.120} & 21.94 & 0.613 & 0.242 & 16.87 & 0.369 & 0.456 \\
\rowcolor{gray!5}\textbf{w/ \prelim~\cite{wang2025zpressor}} & 24.89 & 0.769 & 0.136 & \underline{24.22} & \textbf{0.747} & \textbf{0.164} & \underline{23.67} & \underline{0.727} & \underline{0.167} \\
\rowcolor{gray!12}\textbf{w/ \method} & \underline{25.60} & \textbf{0.798} & \underline{0.128} & \textbf{24.27} & \underline{0.742} & \underline{0.165} & \textbf{24.06} & \textbf{0.734} & \textbf{0.162} \\
\bottomrule
\end{tabular}}
\end{table*}

Compressing a dense capture into few anchors requires stronger cross-view aggregation than lightly compressing a sparse set. So that one checkpoint per backbone adapts across compression ratios, we encode the runtime state into $\mathbf{c} = [\log(V / A^*),\allowbreak\, A^* / V,\allowbreak\, \log(1 + M)]^\top$ (with $M = |\mathcal{N}_k|$) and pass it through a two-layer SiLU MLP to produce AdaLN-Zero scale, shift, and gate modulations for the cross-attention, self-attention, and FFN sublayers (Fig.~\ref{fig:pipeline})~\cite{peebles2023dit}. Because support views inside $\mathcal{N}_k$ still vary substantially in overlap with anchor $a_k$, treating all support tokens equally allows weakly overlapping frames to dilute attention. In each cross-attention layer, we therefore add a visual log-affinity bias $\omega_h \log(S_{a_k, j} + \epsilon)$ to the attention logits between anchor $a_k$ and all tokens of support view $j \in \mathcal{N}_k$, which acts inside softmax as a learnable multiplicative prior $(S_{a_k, j} + \epsilon)^{\omega_h}$ that upweights strongly overlapping views while softly downweighting marginal ones. Here, $\epsilon > 0$ ensures numerical stability and $\omega_h$ is a learnable scalar initialized to unity for each attention head $h$. To avoid materializing an explicit dense bias matrix, we append the bias term as a rank-one augmented query and key channel so that exact log-affinity cross-attention runs natively inside FlashAttention-2~\cite{dao2023flashattn2} in linear memory.

Unconstrained fusion layers can shift anchor tokens away from the feature manifold expected by frozen latent NVS decoders. We therefore parameterize each compressed anchor as a gated residual around its raw input tokens via
\begin{equation}
\begin{aligned}
\mathbf{Z}_k &= \mathbf{X}_{a_k} + \mathrm{sigmoid}(g)\, \Delta \boldsymbol{\mu}_k, \\
\Delta \boldsymbol{\mu}_k &= \mathbf{W}_o\, \mathcal{F}\!\bigl(\mathbf{X}_{a_k}, \mathbf{X}_{\mathcal{N}_k}, \mathbf{c}\bigr),
\end{aligned}
\label{eq:res_gate}
\end{equation}
where $\mathcal{F}$ denotes the $L$-block AdaLN-Zero stack, $\mathbf{W}_o$ is a zero-initialized linear projection, and $g$ is a learnable scalar gate logit initialized at $g_0 < 0$. Zero-initializing $\mathbf{W}_o$ enforces an exact identity map $\mathbf{Z}_k \equiv \mathbf{X}_{a_k}$ at initialization~\cite{peebles2023dit}, while the bounded scalar gate $\mathrm{sigmoid}(g)$ moderates early residual updates to prevent manifold drift in frozen latent renderers (ablated in Table~\ref{tab:ablation_components}). For pixel-level encoders such as pixelSplat~\cite{charatan2024pixelsplat}, $\mathcal{F}$ computes the residual on a coarser working grid and bilinearly upsamples it before adding $\mathbf{X}_{a_k}$, keeping attention tractable while preserving fine image detail.

Holding the per-view token grid $P$ and channel width $C$ fixed, rendering $T$ target views from $V$ inputs scales linearly as $O(V)$ in memory and Gaussian count for uncompressed explicit 3DGS, and quadratically as $O(T V^2)$ in self-attention cost for uncompressed latent NVS. Target-aware carrier trees~\cite{fan2026tacc} reduce decoding to $O(T A^2)$ but add heavy per-scene tree construction and repeated per-target selection, while precluding a single reusable 3DGS scene. By contrast, \method runs one shared $O(A^* M_{\max})$ fusion pass per scene independent of $V$, and then reuses the $A^*$ anchors for either $O(A^*)$ 3DGS decoding or $O(T (A^*)^2)$ latent rendering.

\subsection{Elastic Training and Backbone Integration}
\label{sec:method_train}

To train one checkpoint per backbone that operates across varying inference budgets, we sample both $V$ and $A$ across narrow and wide trajectories at every training step (Section~\ref{sec:setup}) and optimize
\begin{equation}
\mathcal{L} = \mathcal{L}_{\mathrm{MSE}} + w_{\mathrm{lpips}}\,\mathcal{L}_{\mathrm{LPIPS}} + \beta\,\mathcal{L}_{\mathrm{KL}},
\label{eq:loss}
\end{equation}
where $\mathcal{L}_{\mathrm{MSE}}$ and $\mathcal{L}_{\mathrm{LPIPS}}$ supervise novel-view RGB synthesis with perceptual weight $w_{\mathrm{lpips}}$. For the variational IB term $\mathcal{L}_{\mathrm{KL}}$, a parallel linear head alongside $\mathbf{W}_o$ in Eq.~(\ref{eq:res_gate}) predicts per-token, per-channel residual log-variances $\log \boldsymbol{\sigma}_k^2 \in \mathbb{R}^{P \times C}$, defining a channel-independent (diagonal) Gaussian posterior $q(\Delta\mathbf{z}_k \mid \mathbf{X}) = \mathcal{N}(\Delta\boldsymbol{\mu}_k, \mathrm{diag}(\boldsymbol{\sigma}_k^2))$ over the fusion residual. During training, we draw $\Delta\mathbf{z}_k = \Delta\boldsymbol{\mu}_k + \boldsymbol{\sigma}_k \odot \boldsymbol{\varepsilon}$ with $\boldsymbol{\varepsilon} \sim \mathcal{N}(\mathbf{0}, \mathbf{I})$, substitute $\Delta\mathbf{z}_k$ for $\Delta\boldsymbol{\mu}_k$ in Eq.~(\ref{eq:res_gate}), and penalize $D_{\mathrm{KL}}(q(\Delta\mathbf{z}_k \mid \mathbf{X}) \,\|\, \mathcal{N}(\mathbf{0}, \mathbf{I}))$~\cite{alemi2017vib,wang2025zpressor}; at inference, we use the deterministic mean $\Delta\boldsymbol{\mu}_k$. Applying VIB to the residual rather than directly to $\mathbf{Z}_k$ regularizes newly fused information while preserving the raw anchor manifold at initialization.

Because \method compresses strictly along the view axis, the same architecture inserts directly into all six backbones without altering their decoders. Specifically, it sits before cost-volume or epipolar depth estimation in DepthSplat~\cite{xu2025depthsplat}, MVSplat~\cite{chen2024mvsplat}, and pixelSplat~\cite{charatan2024pixelsplat}, between the VGGT~\cite{wang2025vggt} Reconstructor and frozen Renderer in LagerNVS~\cite{szymanowicz2026lagernvs}, after posed patch tokenization in LVSM Decoder-Only~\cite{jin2025lvsm}, and in place of the native token compressor in CLiFT~\cite{wang2025clift}.

\section{Experiments}
\label{sec:experiments}

We evaluate \method across six pretrained backbones covering explicit feed-forward 3DGS and latent NVS. Throughout all experiments, each backbone uses a single pose-free \method checkpoint without per-dataset or per-scene tuning.

\begin{figure*}[!t]
\centering
\includegraphics[width=\textwidth]{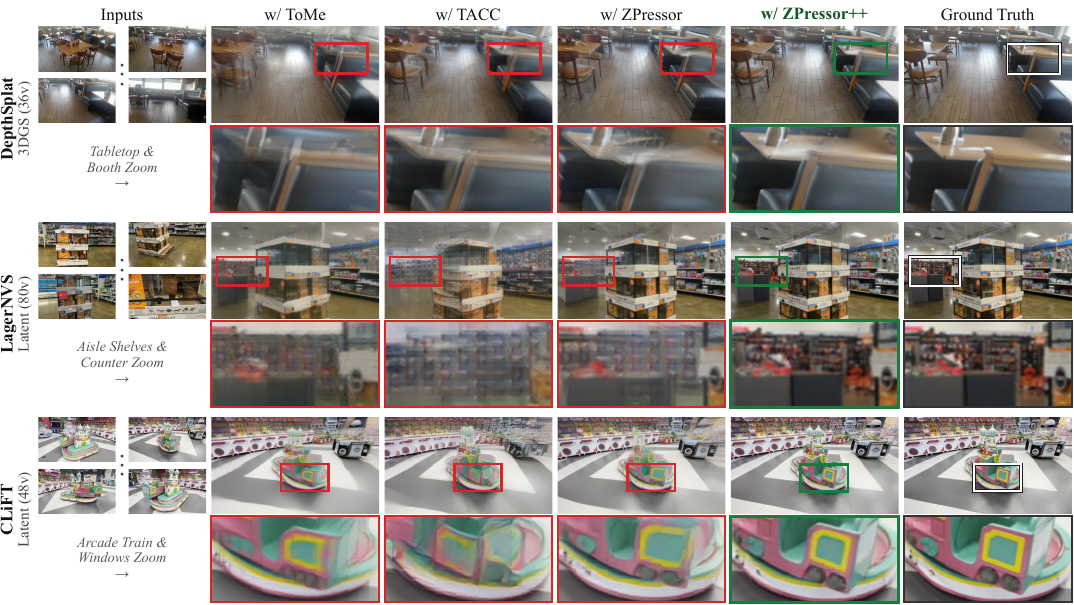}
\caption{\textbf{Qualitative comparisons on DL3DV-10K~\cite{ling2024dl3dv} across explicit 3DGS and latent NVS.} Rows compare DepthSplat~\cite{xu2025depthsplat} at 36 source views, LagerNVS~\cite{szymanowicz2026lagernvs} at 80 source views, and CLiFT~\cite{wang2025clift} at 48 source views against ToMe~\cite{bolya2023tome}, TACC~\cite{fan2026tacc}, and \prelim~\cite{wang2025zpressor}, with magnified local crops directly beneath each render (green border for \method). \method eliminates tabletop tearing, haze, and booth-edge ghosting in explicit 3DGS, and prevents shelf blur, ghosting, and warped train geometry on latent NVS.}
\label{fig:qual_dl3dv}
\end{figure*}

\begin{table*}[!t]
\centering
\caption{\textbf{Quantitative comparisons on RealEstate10K~\cite{zhou2018re10k}.} RE10K-trained backbones are evaluated in-domain across explicit 3DGS and latent NVS under increasing source view counts, comparing fixed-budget baselines at their default per-backbone budgets against pose-free adaptive \method from one checkpoint per backbone. Best entries are \textbf{bold} and second-best \underline{underlined}.}
\label{tab:main_re10k}
{\footnotesize\setlength{\tabcolsep}{11.0pt}\renewcommand{\arraystretch}{1.00}
\begin{tabular}{lccccccccc}
\toprule
\multirow{2}{*}{Method} & \multicolumn{3}{c}{Moderate} & \multicolumn{3}{c}{Dense} & \multicolumn{3}{c}{Ultra-Dense} \\
\cmidrule(lr){2-4}\cmidrule(lr){5-7}\cmidrule(lr){8-10}
 & PSNR$\uparrow$ & SSIM$\uparrow$ & LPIPS$\downarrow$ & PSNR$\uparrow$ & SSIM$\uparrow$ & LPIPS$\downarrow$ & PSNR$\uparrow$ & SSIM$\uparrow$ & LPIPS$\downarrow$ \\
\midrule
\multicolumn{10}{l}{\textit{pixelSplat~\cite{charatan2024pixelsplat} (Explicit 3DGS, 16 / 24 / 36 Views)}} \\
Base & \oom & \oom & \oom & \oom & \oom & \oom & \oom & \oom & \oom \\
w/ ToMe~\cite{bolya2023tome} & 26.20 & 0.871 & 0.145 & 25.87 & 0.867 & 0.150 & 26.13 & 0.871 & 0.144 \\
w/ TACC~\cite{fan2026tacc} & 27.17 & 0.894 & 0.124 & 27.39 & 0.898 & 0.122 & 27.32 & 0.896 & 0.123 \\
\rowcolor{gray!5}\textbf{w/ \prelim~\cite{wang2025zpressor}} & \underline{27.99} & \underline{0.911} & \underline{0.106} & \underline{27.86} & \underline{0.908} & \underline{0.107} & \underline{27.95} & \underline{0.908} & \underline{0.107} \\
\rowcolor{gray!12}\textbf{w/ \method} & \textbf{29.63} & \textbf{0.929} & \textbf{0.086} & \textbf{29.49} & \textbf{0.924} & \textbf{0.089} & \textbf{29.70} & \textbf{0.926} & \textbf{0.087} \\
\midrule
\multicolumn{10}{l}{\textit{MVSplat~\cite{chen2024mvsplat} (Explicit 3DGS, 16 / 24 / 36 Views)}} \\
Base & 19.97 & 0.795 & 0.205 & 19.52 & 0.780 & 0.217 & \oom & \oom & \oom \\
w/ ToMe~\cite{bolya2023tome} & 29.35 & 0.923 & 0.086 & 29.17 & 0.923 & 0.088 & 28.95 & 0.920 & 0.088 \\
w/ TACC~\cite{fan2026tacc} & 30.11 & 0.933 & 0.080 & 30.53 & 0.936 & 0.077 & 30.50 & 0.936 & 0.077 \\
\rowcolor{gray!5}\textbf{w/ \prelim~\cite{wang2025zpressor}} & \textbf{31.02} & \textbf{0.942} & \textbf{0.074} & \textbf{30.99} & \textbf{0.939} & \textbf{0.074} & \textbf{31.03} & \textbf{0.940} & \textbf{0.073} \\
\rowcolor{gray!12}\textbf{w/ \method} & \underline{30.67} & \underline{0.938} & \textbf{0.074} & \underline{30.73} & \underline{0.935} & \underline{0.075} & \underline{30.77} & \underline{0.937} & \underline{0.075} \\
\midrule
\multicolumn{10}{l}{\textit{LVSM Decoder-Only~\cite{jin2025lvsm} (Latent NVS, 24 / 48 / 80 Views)}} \\
Full-Context & 27.24 & 0.882 & 0.114 & 25.95 & 0.854 & 0.137 & 25.33 & 0.836 & 0.157 \\
w/ ToMe~\cite{bolya2023tome} & 21.53 & 0.691 & 0.248 & 20.63 & 0.650 & 0.294 & 20.25 & 0.630 & 0.322 \\
w/ TACC~\cite{fan2026tacc} & 25.81 & 0.818 & 0.175 & 22.58 & 0.708 & 0.293 & 22.16 & 0.693 & 0.311 \\
\rowcolor{gray!5}\textbf{w/ \prelim~\cite{wang2025zpressor}} & \underline{30.03} & \underline{0.921} & \underline{0.082} & \underline{29.03} & \underline{0.914} & \underline{0.089} & \underline{28.91} & \underline{0.909} & \underline{0.091} \\
\rowcolor{gray!12}\textbf{w/ \method} & \textbf{31.14} & \textbf{0.932} & \textbf{0.079} & \textbf{30.09} & \textbf{0.925} & \textbf{0.083} & \textbf{30.29} & \textbf{0.926} & \textbf{0.083} \\
\bottomrule
\end{tabular}}
\end{table*}

\begin{figure*}[!t]
\centering
\includegraphics[width=\textwidth]{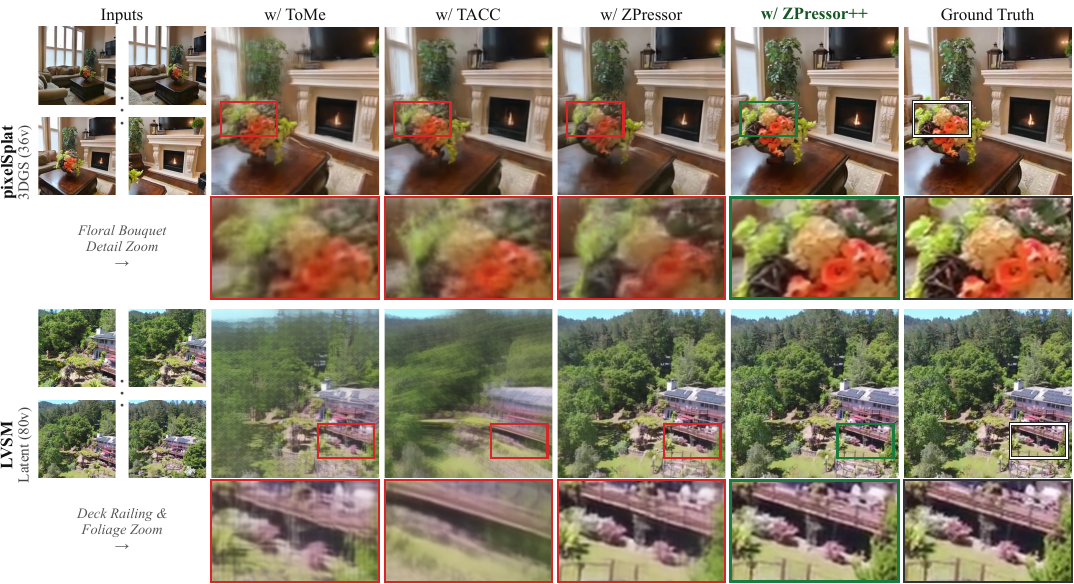}
\caption{\textbf{Qualitative comparisons on RealEstate10K~\cite{zhou2018re10k} across explicit 3DGS and latent NVS.} Rows compare pixelSplat~\cite{charatan2024pixelsplat} at 36 source views and LVSM Decoder-Only~\cite{jin2025lvsm} at 80 source views against ToMe~\cite{bolya2023tome}, TACC~\cite{fan2026tacc}, and \prelim~\cite{wang2025zpressor}, with magnified local crops beneath each render. Pose-free overlapping fusion eliminates smeared floral bouquets, deck-railing ghosting, and directional blur while faithfully matching ground truth.}
\label{fig:qual_re10k}
\end{figure*}

\begin{table*}[!t]
\centering
\caption{\textbf{Zero-shot cross-dataset generalization.} RE10K-trained~\cite{zhou2018re10k} checkpoints are evaluated without fine-tuning on outdoor ACID~\cite{liu2021acid} (explicit 3DGS) and real-world DL3DV~\cite{ling2024dl3dv} orbits (latent NVS) under increasing source view counts, comparing fixed-budget baselines at their default budgets against pose-free adaptive \method. Best entries are \textbf{bold} and second-best \underline{underlined}.}
\label{tab:cross_dataset}
{\footnotesize\setlength{\tabcolsep}{11.0pt}\renewcommand{\arraystretch}{1.00}
\begin{tabular}{lccccccccc}
\toprule
\multirow{2}{*}{Method} & \multicolumn{3}{c}{Moderate} & \multicolumn{3}{c}{Dense} & \multicolumn{3}{c}{Ultra-Dense} \\
\cmidrule(lr){2-4}\cmidrule(lr){5-7}\cmidrule(lr){8-10}
 & PSNR$\uparrow$ & SSIM$\uparrow$ & LPIPS$\downarrow$ & PSNR$\uparrow$ & SSIM$\uparrow$ & LPIPS$\downarrow$ & PSNR$\uparrow$ & SSIM$\uparrow$ & LPIPS$\downarrow$ \\
\midrule
\multicolumn{10}{l}{\textit{RE10K $\rightarrow$ ACID, pixelSplat~\cite{charatan2024pixelsplat} (Explicit 3DGS, 16 / 24 / 36 Views)}} \\
Base & \oom & \oom & \oom & \oom & \oom & \oom & \oom & \oom & \oom \\
w/ ToMe~\cite{bolya2023tome} & 29.05 & 0.872 & 0.162 & 28.15 & 0.830 & 0.190 & 27.96 & 0.819 & 0.184 \\
w/ TACC~\cite{fan2026tacc} & 29.43 & 0.892 & 0.140 & \underline{29.52} & 0.894 & 0.140 & \underline{29.57} & 0.896 & 0.139 \\
\rowcolor{gray!5}\textbf{w/ \prelim~\cite{wang2025zpressor}} & \underline{29.46} & \underline{0.903} & \underline{0.129} & 29.48 & \underline{0.903} & \underline{0.129} & 29.44 & \underline{0.903} & \underline{0.128} \\
\rowcolor{gray!12}\textbf{w/ \method} & \textbf{30.95} & \textbf{0.927} & \textbf{0.101} & \textbf{30.71} & \textbf{0.923} & \textbf{0.104} & \textbf{30.89} & \textbf{0.925} & \textbf{0.102} \\
\midrule
\multicolumn{10}{l}{\textit{RE10K $\rightarrow$ DL3DV, LVSM Decoder-Only~\cite{jin2025lvsm} (Latent NVS, 48 / 80 / 120 Views)}} \\
Full-Context & 17.67 & 0.434 & 0.496 & 16.75 & 0.398 & 0.531 & 16.73 & 0.376 & 0.548 \\
w/ TACC~\cite{fan2026tacc} & \textbf{19.00} & 0.484 & 0.428 & 16.87 & 0.382 & 0.546 & 16.20 & 0.350 & 0.616 \\
\rowcolor{gray!5}\textbf{w/ \prelim~\cite{wang2025zpressor}} & \underline{18.67} & \textbf{0.506} & \textbf{0.419} & \underline{17.59} & \underline{0.470} & \underline{0.442} & \textbf{17.51} & \textbf{0.454} & \underline{0.471} \\
\rowcolor{gray!12}\textbf{w/ \method} & 18.27 & \underline{0.487} & \underline{0.426} & \textbf{17.90} & \textbf{0.491} & \textbf{0.426} & \underline{17.44} & \underline{0.449} & \textbf{0.463} \\
\bottomrule
\end{tabular}}
\end{table*}

\subsection{Experimental Setup}
\label{sec:setup}

\begin{figure*}[!t]
\centering
\includegraphics[width=\textwidth]{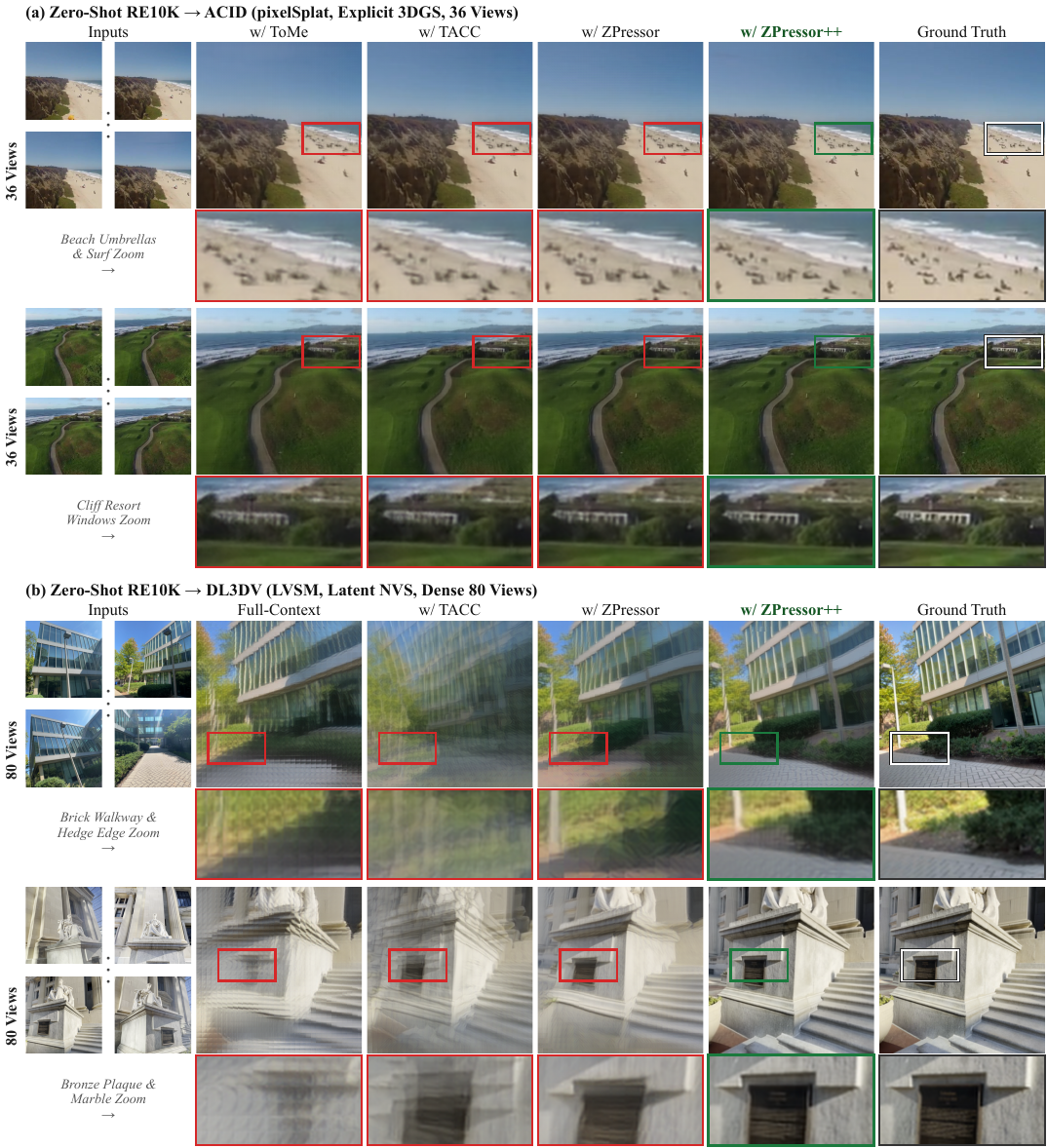}
\caption{\textbf{Qualitative zero-shot cross-dataset generalization with magnified local crops.} (a) RE10K-trained~\cite{zhou2018re10k} pixelSplat~\cite{charatan2024pixelsplat} evaluated zero-shot on 36-view outdoor ACID~\cite{liu2021acid} scenes eliminates coastal blur and ghosting while resolving sharp beach umbrellas, surf lines, and coastal resort windows. (b) RE10K-trained LVSM~\cite{jin2025lvsm} evaluated zero-shot on 80-view DL3DV~\cite{ling2024dl3dv} orbits eliminates checkerboard grids, directional washout, and dark boundary smear seen in Full-Context, TACC~\cite{fan2026tacc}, and \prelim~\cite{wang2025zpressor}, recovering crisp brick paving, facade geometry, bronze plaque edges, and carved marble molding.}
\label{fig:qual_zeroshot}
\end{figure*}

\begin{figure*}[!t]
\centering
\includegraphics[width=\textwidth]{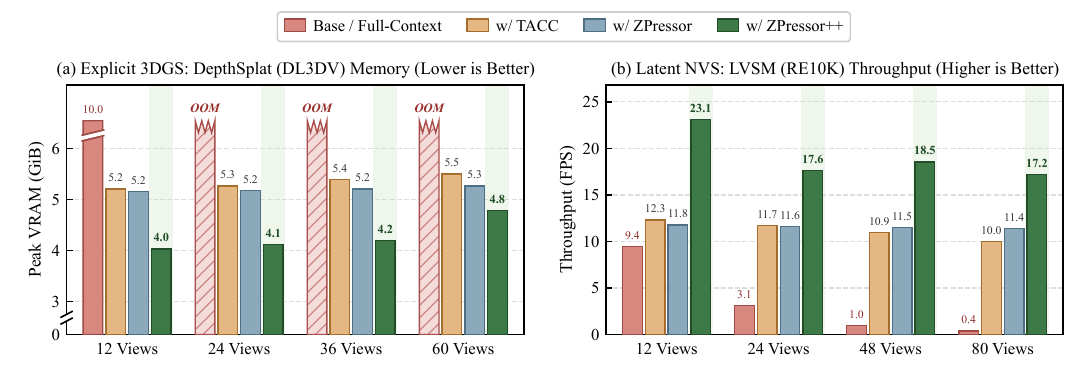}
\caption{\textbf{View-count scaling of peak GPU memory and inference throughput under unified adaptive sizing.} (a) On explicit 3DGS with DepthSplat~\cite{xu2025depthsplat} on DL3DV~\cite{ling2024dl3dv}, uncompressed Base quickly exhausts single-GPU memory, whereas adaptive \method maintains the lowest peak GPU memory across all view densities below both TACC~\cite{fan2026tacc} and \prelim~\cite{wang2025zpressor}. (b) On latent NVS with LVSM~\cite{jin2025lvsm} on RE10K~\cite{zhou2018re10k} under unified single-deployment evaluation, fixed-budget TACC and \prelim must retain wide-orbit anchor budgets without manual retuning, whereas pose-free \method contracts its budget automatically on high-overlap walkthroughs and leads throughput across every view count.}
\label{fig:e2e_efficiency}
\end{figure*}

\begin{table*}[!t]
\centering
\caption{\textbf{Matched-budget fairness and camera-span adaptation at 36 source views.} On both narrow and wide trajectories of DL3DV-10K~\cite{ling2024dl3dv} and RealEstate10K~\cite{zhou2018re10k}, a single \method checkpoint already outperforms all baselines at the exact matched anchor budget ($A{=}6$ or $A{=}4$). Enabling automatic sizing (Auto $A^*$) further expands mean anchors (Avg.~$A$) on wide spans for additional fidelity gains. Best quality entries are \textbf{bold} and second-best \underline{underlined}.}
\label{tab:camera_span}
{\footnotesize\setlength{\tabcolsep}{10.5pt}\renewcommand{\arraystretch}{1.00}
\begin{tabular}{lcccccccc}
\toprule
\multirow{2}{*}{Method} & \multicolumn{4}{c}{Narrow Span} & \multicolumn{4}{c}{Wide Span} \\
\cmidrule(lr){2-5}\cmidrule(lr){6-9}
 & PSNR$\uparrow$ & SSIM$\uparrow$ & LPIPS$\downarrow$ & Avg.~$A$ & PSNR$\uparrow$ & SSIM$\uparrow$ & LPIPS$\downarrow$ & Avg.~$A$ \\
\midrule
\multicolumn{9}{l}{\textit{DepthSplat~\cite{xu2025depthsplat} (DL3DV-10K, 36 Views)}} \\
Base & \oom & \oom & \oom & -- & \oom & \oom & \oom & -- \\
w/ ToMe~\cite{bolya2023tome} ($A{=}6$) & 21.41 & 0.669 & 0.256 & 6.00 & 18.79 & 0.562 & 0.349 & 6.00 \\
w/ TACC~\cite{fan2026tacc} ($A{=}6$) & 22.13 & 0.700 & 0.229 & 6.00 & 19.00 & 0.562 & 0.342 & 6.00 \\
\rowcolor{gray!5}\textbf{w/ \prelim~\cite{wang2025zpressor} ($A{=}6$)} & 22.79 & 0.743 & 0.204 & 6.00 & 19.73 & 0.605 & 0.313 & 6.00 \\
\rowcolor{gray!9}\textbf{w/ \method ($A{=}6$, Matched)} & \underline{23.17} & \underline{0.753} & \underline{0.197} & 6.00 & \underline{19.95} & \underline{0.626} & \underline{0.302} & 6.00 \\
\rowcolor{gray!14}\textbf{w/ \method (Auto $A^*$)} & \textbf{23.59} & \textbf{0.773} & \textbf{0.181} & 7.00 & \textbf{20.61} & \textbf{0.654} & \textbf{0.274} & 8.69 \\
\midrule
\multicolumn{9}{l}{\textit{pixelSplat~\cite{charatan2024pixelsplat} (RealEstate10K, 36 Views)}} \\
Base & \oom & \oom & \oom & -- & \oom & \oom & \oom & -- \\
w/ ToMe~\cite{bolya2023tome} ($A{=}4$) & 26.13 & 0.871 & 0.144 & 4.00 & 23.29 & 0.803 & 0.213 & 4.00 \\
w/ TACC~\cite{fan2026tacc} ($A{=}4$) & 27.32 & 0.896 & 0.123 & 4.00 & 24.77 & 0.842 & 0.180 & 4.00 \\
\rowcolor{gray!5}\textbf{w/ \prelim~\cite{wang2025zpressor} ($A{=}4$)} & 27.95 & 0.908 & 0.107 & 4.00 & 25.60 & 0.867 & 0.150 & 4.00 \\
\rowcolor{gray!9}\textbf{w/ \method ($A{=}4$, Matched)} & \underline{28.67} & \underline{0.916} & \underline{0.095} & 4.00 & \underline{25.92} & \underline{0.875} & \underline{0.139} & 4.00 \\
\rowcolor{gray!14}\textbf{w/ \method (Auto $A^*$)} & \textbf{29.70} & \textbf{0.926} & \textbf{0.087} & 5.88 & \textbf{27.89} & \textbf{0.906} & \textbf{0.111} & 7.50 \\
\bottomrule
\end{tabular}}
\end{table*}

\boldstart{Datasets.} We evaluate on three multi-view benchmarks spanning outdoor orbits, indoor walkthroughs, and cross-dataset transfer. DL3DV-10K~\cite{ling2024dl3dv} contains wide-baseline real-world indoor and outdoor trajectories and serves as the in-domain benchmark for DepthSplat~\cite{xu2025depthsplat}, CLiFT~\cite{wang2025clift}, and LagerNVS~\cite{szymanowicz2026lagernvs}. RealEstate10K, abbreviated RE10K~\cite{zhou2018re10k}, provides smoother indoor walkthroughs serving as the in-domain benchmark for pixelSplat~\cite{charatan2024pixelsplat}, LVSM Decoder-Only~\cite{jin2025lvsm}, and MVSplat~\cite{chen2024mvsplat}. ACID~\cite{liu2021acid} supplies coastal outdoor captures reserved strictly for zero-shot evaluation of RE10K-trained pixelSplat, while RE10K-trained LVSM is evaluated zero-shot on dense DL3DV-10K orbits up to 120 views. Each backbone runs at its native resolution, namely $256 \times 448$ for DepthSplat and CLiFT and $256 \times 256$ for the other four backbones, with strictly disjoint context and target views.

\boldstart{Baselines.} We attach \method to six official pretrained backbones, namely DepthSplat~\cite{xu2025depthsplat}, MVSplat~\cite{chen2024mvsplat}, and pixelSplat~\cite{charatan2024pixelsplat} for explicit 3DGS, and CLiFT~\cite{wang2025clift}, LagerNVS~\cite{szymanowicz2026lagernvs}, and LVSM Decoder-Only~\cite{jin2025lvsm} for latent NVS. We compare against the uncompressed Base or Full-Context model, training-free token merging ToMe~\cite{bolya2023tome}, target-aware carrier compression TACC~\cite{fan2026tacc}, and our prior method \prelim~\cite{wang2025zpressor} on a single A100-80GB GPU.

\boldstart{Evaluation metrics.} Rendering fidelity is measured by PSNR, SSIM~\cite{wang2004ssim}, and LPIPS~\cite{zhang2018lpips}. Under BF16 inference with FlashAttention-2~\cite{dao2023flashattn2}, we report end-to-end latency in milliseconds, throughput in frames per second, abbreviated FPS, peak GPU memory in GiB, and mean adaptive anchor count. Configurations exceeding single-GPU memory are marked as \oom, while runtime and memory scaling profiles are presented in Fig.~\ref{fig:e2e_efficiency} and Table~\ref{tab:multi_target}.

\boldstart{Implementation details.} Following Section~\ref{sec:method}, \method employs $L = 8$ Pre-LN AdaLN-Zero~\cite{peebles2023dit} fusion blocks operating at the native channel width and spatial token resolution of each backbone, using a $64 \times 64$ working grid with a full-resolution anchor skip for pixelSplat~\cite{charatan2024pixelsplat}. Each cross-attention layer uses rank-1 augmented FlashAttention-2~\cite{dao2023flashattn2} log-affinity bias with $\epsilon = 10^{-4}$, support cap $M_{\max} = 12$, residual gate initialization $g_0 = -2.0$, and variational IB weight $\beta = 10^{-5}$. Spectral-entropy sizing in Eq.~(\ref{eq:erank}) fixes $[A_{\min}, A_{\max}] = [4, 10]$ with one encoder-family calibration pair per paradigm: $\eta = 3.0, \gamma = 4.0$ for CNN explicit 3DGS encoders and $\eta = 2.5, \gamma = 2.5$ for ViT latent NVS encoders. Both pairs stay constant across all datasets and trajectories without tuning. Starting from official pretrained weights, models are optimized with distributed BF16 AdamW~\cite{loshchilov2019adamw} using linear warmup, cosine learning-rate decay, and gradient clipping while sampling target anchor budgets uniformly from $\{4, \dots, 10\}$ with $A < V$ at every step. For frozen latent NVS backbones, only the \method module is updated while sampling dense context trajectories, whereas for explicit 3DGS backbones, \method is trained jointly under dense multi-view curricula with FP32 CUDA rasterization.

\subsection{Main Multi-Paradigm Benchmarks}
\label{sec:exp_main}

\boldstart{In-domain multi-view scaling.} Dense multi-view captures expose distinct failure modes across the two feed-forward NVS paradigms. In pixel-aligned explicit 3DGS, generating primitives independently for every input pixel rapidly exhausts single-GPU memory and amplifies small depth discrepancies into layered floaters. In latent NVS transformers, attending jointly over dozens of redundant frames dilutes attention weights and degrades reconstruction sharpness. Training-free token merging via ToMe~\cite{bolya2023tome} relieves token count, yet merging patches purely by appearance disrupts the regular spatial grid and epipolar structure expected by 3D decoders.

As shown in Tables~\ref{tab:main_dl3dv} and~\ref{tab:main_re10k}, attaching \method consistently addresses both failure regimes across all six backbones. On wide-baseline DL3DV-10K~\cite{ling2024dl3dv} captures, replacing pose-based hard partitioning with overlapping visual support removes the double-exposure ghosting and boundary seams observed in \prelim~\cite{wang2025zpressor} on explicit 3DGS, while preserving crisp fine structures on frozen latent decoders (Fig.~\ref{fig:qual_dl3dv}). By contrast, target-aware TACC~\cite{fan2026tacc} deteriorates steeply as view density increases because deeper per-view carrier trees accumulate pooling errors without cross-view fusion. On smoother indoor RealEstate10K~\cite{zhou2018re10k} walkthroughs, higher inter-frame overlap allows spectral-entropy sizing to contract the anchor budget automatically while still suppressing floral smearing, railing ghosting, and directional blur (Fig.~\ref{fig:qual_re10k}). On MVSplat~\cite{chen2024mvsplat}, this tighter automatic budget eliminates ultra-dense memory exhaustion and outperforms ToMe and TACC across all densities. Querying the same ratio-conditioned checkpoint at a slightly larger anchor count further closes and surpasses the narrow gap to fixed six-anchor \prelim without retraining.

\begin{table}[!t]
\centering
\caption{\textbf{Multi-target amortization on 80-view RealEstate10K~\cite{zhou2018re10k} LVSM~\cite{jin2025lvsm}.} Single-A100 throughput (FPS$\uparrow$) across target views $T$, where adaptive \method averages 4.25 anchors. Best entries are \textbf{bold} and second-best \underline{underlined}.}
\label{tab:multi_target}
{\footnotesize\setlength{\tabcolsep}{5.5pt}\renewcommand{\arraystretch}{1.04}
\begin{tabular}{lccccc}
\toprule
\multirow{2}{*}{Method} & \multicolumn{5}{c}{Throughput (FPS$\uparrow$) across Target Views $T$} \\
\cmidrule(lr){2-6}
 & $T{=}1$ & $T{=}4$ & $T{=}8$ & $T{=}16$ & $T{=}32$ \\
\midrule
Full-Context & 0.32 & 0.32 & 0.32 & 0.32 & 0.32 \\
w/ TACC~\cite{fan2026tacc} ($A{=}10$) & 6.07 & 6.59 & 6.69 & 6.73 & 6.66 \\
\rowcolor{gray!5}\textbf{w/ \prelim~\cite{wang2025zpressor} ($A{=}10$)} & \underline{6.53} & \underline{9.45} & \underline{10.09} & \underline{10.47} & \underline{10.71} \\
\rowcolor{gray!12}\textbf{w/ \method} & \textbf{9.83} & \textbf{20.67} & \textbf{24.59} & \textbf{26.96} & \textbf{28.48} \\
\bottomrule
\end{tabular}}
\end{table}

\begin{table*}[!t]
\centering
\begin{minipage}[t]{0.494\textwidth}
\centering
\caption{\textbf{Pose noise invariance on 36-view DL3DV~\cite{ling2024dl3dv} DepthSplat~\cite{xu2025depthsplat}.} Single-A100 split perturbing only compressor poses, where Drift is changed anchor ratio. Best PSNR and noisy drift are \textbf{bold}.}
\label{tab:pose_noise}
{\footnotesize\setlength{\tabcolsep}{4.3pt}\renewcommand{\arraystretch}{1.02}
\begin{tabular}{lcccccc}
\toprule
\multirow{2}{*}{Perturbation} & \multicolumn{2}{c}{w/ TACC~\cite{fan2026tacc}} & \multicolumn{2}{c}{\textbf{w/ \prelim~\cite{wang2025zpressor}}} & \multicolumn{2}{c}{\textbf{w/ \method}} \\
\cmidrule(lr){2-3}\cmidrule(lr){4-5}\cmidrule(lr){6-7}
 & PSNR$\uparrow$ & Drift$\downarrow$ & PSNR$\uparrow$ & Drift$\downarrow$ & PSNR$\uparrow$ & Drift$\downarrow$ \\
\midrule
Clean & 22.14 & 0.0\% & \cellcolor{gray!5}22.79 & \cellcolor{gray!5}0.0\% & \cellcolor{gray!12}\textbf{23.55} & \cellcolor{gray!12}0.0\% \\
$1^\circ / 1\%R$ & 22.08 & 13.5\% & \cellcolor{gray!5}22.91 & \cellcolor{gray!5}33.3\% & \cellcolor{gray!12}\textbf{23.55} & \cellcolor{gray!12}\textbf{0.0\%} \\
$3^\circ / 3\%R$ & 21.87 & 46.9\% & \cellcolor{gray!5}23.00 & \cellcolor{gray!5}56.3\% & \cellcolor{gray!12}\textbf{23.55} & \cellcolor{gray!12}\textbf{0.0\%} \\
$5^\circ / 5\%R$ & 21.86 & 64.6\% & \cellcolor{gray!5}22.84 & \cellcolor{gray!5}62.5\% & \cellcolor{gray!12}\textbf{23.55} & \cellcolor{gray!12}\textbf{0.0\%} \\
Outliers & 22.11 & 17.7\% & \cellcolor{gray!5}22.75 & \cellcolor{gray!5}38.5\% & \cellcolor{gray!12}\textbf{23.55} & \cellcolor{gray!12}\textbf{0.0\%} \\
\bottomrule
\end{tabular}}
\end{minipage}\hfill
\begin{minipage}[t]{0.484\textwidth}
\centering
\caption{\textbf{Cross-view fusion verification on 80-view RE10K~\cite{zhou2018re10k} LVSM~\cite{jin2025lvsm}.} Support cap $M_{\max}$ varies on one frozen adaptive checkpoint (Table~\ref{tab:multi_target} split). Best quality is \textbf{bold}, second \underline{underlined}.}
\label{tab:fusion_verify}
{\footnotesize\setlength{\tabcolsep}{3.4pt}\renewcommand{\arraystretch}{0.99}
\begin{tabular}{lccccc}
\toprule
\multirow{2}{*}{Configuration} & \multirow{2}{*}{PSNR$\uparrow$} & \multirow{2}{*}{SSIM$\uparrow$} & \multirow{2}{*}{LPIPS$\downarrow$} & Lat.$\downarrow$ & Mem.$\downarrow$ \\
 &  &  &  & (ms) & (GiB) \\
\midrule
w/o Fusion ($M{=}0$) & 27.70 & 0.893 & 0.108 & 96.4 & 1.96 \\
Anchor self-fusion & 27.49 & 0.895 & 0.106 & 106.1 & 2.01 \\
Top-$M$ ($M_{\max}{=}2$) & 28.03 & 0.901 & 0.099 & 106.1 & 2.00 \\
Top-$M$ ($M_{\max}{=}4$) & 29.44 & 0.914 & 0.089 & 108.5 & 2.00 \\
Top-$M$ ($M_{\max}{=}8$) & \underline{29.88} & \textbf{0.917} & \textbf{0.086} & 118.8 & 2.10 \\
\rowcolor{gray!10}\textbf{Default ($M_{\max}{=}12$)} & \textbf{29.89} & \textbf{0.917} & \textbf{0.086} & 126.2 & 2.29 \\
\bottomrule
\end{tabular}}
\end{minipage}
\end{table*}

\begin{table*}[!t]
\centering
\caption{\textbf{Ablation on core architectural and objective components.} Each variant removes one component from \method under unified adaptive sizing on 36-view narrow DL3DV~\cite{ling2024dl3dv} DepthSplat~\cite{xu2025depthsplat} and 80-view DL3DV LagerNVS~\cite{szymanowicz2026lagernvs}, with fixed budgets $A{=}6$ and $A{=}10$ replacing spectral-entropy sizing in the corresponding ablation. Best entries are \textbf{bold} and second-best \underline{underlined}.}
\label{tab:ablation_components}
{\footnotesize\setlength{\tabcolsep}{18.0pt}\renewcommand{\arraystretch}{0.95}
\begin{tabular}{lcccccc}
\toprule
\multirow{2}{*}{Variant} & \multicolumn{3}{c}{DepthSplat (36 Views)} & \multicolumn{3}{c}{LagerNVS (80 Views)} \\
\cmidrule(lr){2-4}\cmidrule(lr){5-7}
 & PSNR$\uparrow$ & SSIM$\uparrow$ & LPIPS$\downarrow$ & PSNR$\uparrow$ & SSIM$\uparrow$ & LPIPS$\downarrow$ \\
\midrule
w/o Variational IB regularization & \underline{23.52} & 0.769 & 0.183 & 23.89 & \underline{0.728} & 0.166 \\
w/o Spectral-entropy sizing & 23.36 & 0.761 & 0.190 & 23.89 & \underline{0.728} & 0.166 \\
w/o Log-affinity attention bias & 23.39 & 0.771 & \underline{0.182} & \underline{23.93} & \underline{0.728} & \underline{0.165} \\
w/o Compression-ratio AdaLN-Zero & 23.48 & \underline{0.772} & \underline{0.182} & 23.67 & 0.717 & 0.172 \\
w/o Zero-initialized residual gate & 22.25 & 0.730 & 0.221 & 23.68 & 0.721 & 0.169 \\
\rowcolor{gray!10}\textbf{\method (Full)} & \textbf{23.59} & \textbf{0.773} & \textbf{0.181} & \textbf{24.06} & \textbf{0.734} & \textbf{0.162} \\
\bottomrule
\end{tabular}}
\end{table*}

\boldstart{Zero-shot cross-dataset generalization.} A practical view compressor should transfer across scene geometries without per-dataset calibration or fine-tuning. To test this property, we evaluate RE10K-trained~\cite{zhou2018re10k} checkpoints directly on coastal outdoor ACID~\cite{liu2021acid} captures and dense 360-degree DL3DV~\cite{ling2024dl3dv} orbits (Table~\ref{tab:cross_dataset} and Fig.~\ref{fig:qual_zeroshot}). On ACID, adaptive pixelSplat~\cite{charatan2024pixelsplat} consistently leads every metric across all view counts, recovering crisp beach umbrellas, surf lines, and architectural detail where competing compressors blur or ghost. On wide DL3DV orbits up to 120 views, RE10K-trained LVSM~\cite{jin2025lvsm} automatically expands its anchor capacity to match the broader spatial coverage, leading dense 80-view quality and achieving the strongest perceptual fidelity at 120 views while TACC degrades sharply under deeper merge hierarchies.

\boldstart{Disentangling fusion quality from adaptive sizing.} A natural question is whether the gains of \method come primarily from allocating more anchors on wide trajectories rather than from stronger cross-view feature fusion. To separate these two factors, we evaluate the same checkpoints on narrow and wide 36-view trajectories first under strictly matched anchor budgets and then with automatic spectral-entropy sizing enabled (Table~\ref{tab:camera_span}). Even when locked to the exact anchor count of competing baselines, \method already outperforms ToMe, TACC, and \prelim across all narrow and wide metrics while consuming less peak memory, confirming the benefit of deterministic visual anchor selection and overlapping log-affinity fusion. Enabling pose-free spectral-entropy sizing then expands anchor allocation automatically on wide trajectories where fixed budgets saturate, yielding further improvements in visual fidelity without manual retuning.

\subsection{System Efficiency and Adaptive Scaling}
\label{sec:exp_efficiency}

\begin{figure}[!t]
\centering
\includegraphics[width=\columnwidth]{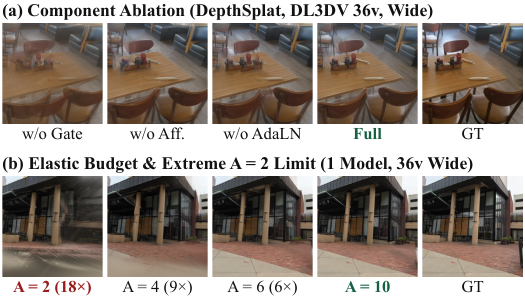}
\caption{\textbf{Visual ablations and extreme-compression boundary behavior on 36-view wide-span DL3DV~\cite{ling2024dl3dv} DepthSplat~\cite{xu2025depthsplat}.} (a) Zoomed crops isolate the visual degradation caused by removing residual gating, log-affinity bias, or AdaLN-Zero~\cite{peebles2023dit} ratio conditioning relative to full \method. (b) Sweeping one checkpoint from extreme 18-fold compression at two anchors up to ten anchors exposes severe streaky floaters under geometric under-coverage that dissolve smoothly into crisp architectural structure as coverage is restored.}
\label{fig:ablation_limits}
\end{figure}

\boldstart{Coverage-adaptive sizing.} An effective multi-view bottleneck should scale with intrinsic scene coverage rather than raw frame count. Evaluating spectral-entropy sizing across all six backbones confirms both desired behaviors from Section~\ref{sec:method_sizing}. When input view count is held fixed while camera trajectories widen from narrow to wide spans, allocated anchors expand monotonically across DepthSplat~\cite{xu2025depthsplat}, MVSplat~\cite{chen2024mvsplat}, pixelSplat~\cite{charatan2024pixelsplat}, LagerNVS~\cite{szymanowicz2026lagernvs}, and LVSM~\cite{jin2025lvsm}, while CLiFT~\cite{wang2025clift} operates near the upper budget bound on wide DL3DV orbits. Conversely, densifying frame sampling tenfold along a fixed path rapidly saturates the spectral effective rank and holds allocated capacity nearly constant, preventing token bloat on redundant captures while reserving budget for genuinely new viewpoints.

\boldstart{Memory and throughput scaling.} Suppressing view redundancy upstream of the decoder directly reshapes system scaling as input density grows (Fig.~\ref{fig:e2e_efficiency}). On explicit 3DGS with DepthSplat, uncompressed per-pixel prediction hits single-GPU memory exhaustion early, whereas compressing redundant frames before depth and Gaussian decoding flattens peak memory smoothly up to 60 views with \method maintaining the lowest footprint alongside higher rendering quality. On latent NVS with LVSM, quadratic self-attention causes uncompressed throughput to collapse as view count rises. Under unified single-deployment evaluation without per-dataset retuning, fixed-budget TACC and \prelim must keep their wide-orbit anchor budgets, whereas \method contracts automatically on high-overlap RE10K walkthroughs to lead throughput at every view count while cutting peak memory by more than half. On wide zero-shot DL3DV orbits and dense LagerNVS sequences, adaptive sizing automatically allocates broader anchor capacity while still achieving substantial speedups and memory savings over uncompressed inference.

\boldstart{Multi-target amortization.} In practical view synthesis, a single scene capture is typically rendered from many target cameras along a continuous path. Query-agnostic compression amortizes the one-time source compression across all target viewpoints, whereas target-aware methods must repeat view selection for every query camera. As verified on frozen 80-view RE10K LVSM (Table~\ref{tab:multi_target}), reusing a compact set of adaptively contracted anchors allows \method throughput to scale rapidly as the number of target views grows, pulling far ahead of both fixed-budget \prelim and per-target TACC, which quickly plateaus under repeated carrier-tree construction.

\subsection{Ablation and Robustness Studies}
\label{sec:exp_ablation}

\boldstart{Invariance to camera pose noise.} Real-world multi-view captures frequently suffer from noisy or corrupted camera poses, which directly threaten pose-based view clustering. To isolate compressor sensitivity from downstream rendering, we perturb only the source poses passed to the compressor on 36-view DL3DV DepthSplat while keeping rendering poses clean (Table~\ref{tab:pose_noise}). Both Gaussian pose noise and sparse outliers destabilize pose-driven routing, shifting a large portion of selected anchors in \prelim and TACC and causing erratic quality swings or steady degradation. Because \method performs capacity sizing, anchor selection, and neighborhood grouping purely in visual feature space, it achieves exact invariance with zero anchor drift and identical reconstruction quality across all perturbation regimes.

\boldstart{Verification of cross-view information fusion.} A key premise of our bottleneck formulation is that anchor views genuinely aggregate complementary visual evidence from support views rather than benefiting merely from extra transformer capacity. Varying the support neighborhood on a single frozen 80-view RE10K LVSM checkpoint without retraining confirms this mechanism (Table~\ref{tab:fusion_verify}). Bypassing fusion leaves raw anchors with incomplete scene evidence, and self-fusing anchors without external support views offers no quality improvement. In contrast, introducing bounded overlapping support views lifts rendering quality monotonically before saturating around eight to twelve neighbors, capturing virtually the entire fusion benefit with only modest latency and memory overhead.

\boldstart{Component ablation and compression boundaries.} Each architectural and objective component of \method targets a distinct failure mode across explicit 3DGS and latent NVS. Removing one component at a time confirms that every module contributes positively across both paradigms, with the full model achieving the best performance on all metrics (Table~\ref{tab:ablation_components} and Fig.~\ref{fig:ablation_limits}(a)). Dropping zero-initialized residual gating causes the sharpest degradation on explicit 3DGS because unconstrained fusion shifts anchor tokens off the pretrained feature manifold, whereas removing compression-ratio AdaLN-Zero hurts dense latent NVS most strongly when a single checkpoint must adapt across budgets. Removing log-affinity attention bias, spectral-entropy sizing, or variational IB regularization each consistently lowers reconstruction fidelity. Sweeping a single wide-span DepthSplat checkpoint down to extreme two-anchor compression further illustrates the physical capacity limit of the bottleneck (Fig.~\ref{fig:ablation_limits}(b)). Under severe geometric under-coverage, occluded regions remain unconstrained and produce streaky floaters that dissolve smoothly as additional anchors restore scene coverage.

\section{Conclusion}
\label{sec:conclusion}

We have presented \method, a unified, pose-free, and query-agnostic view compression framework that scales both explicit feed-forward 3DGS and latent NVS to dense multi-view inputs. Instead of relying on manual anchor counts and camera-pose clustering, \method estimates scene anchor capacity directly from visual similarity across input views. It then selects representative anchors deterministically, fuses overlapping support views through ratio-conditioned AdaLN-Zero~\cite{peebles2023dit} blocks, and applies zero-initialized residual gating so a single checkpoint per backbone operates elastically across runtime budgets on both frozen latent renderers and end-to-end 3DGS models. Across six backbones on DL3DV-10K~\cite{ling2024dl3dv}, RealEstate10K~\cite{zhou2018re10k}, and zero-shot ACID~\cite{liu2021acid}, \method eliminates out-of-memory failures in explicit 3DGS, adapts its anchor capacity automatically to scene coverage, maintains exact invariance to pose noise, outperforms fixed-budget and target-aware baselines in rendering quality, and substantially accelerates dense latent NVS inference. Future directions include combining view-axis compression with spatial token reduction, extending visual-affinity bottlenecks to dynamic 4D scenes, and adapting our anchor latents into an online updatable memory for streaming captures where incoming views are compressed incrementally without storing all $V$ frames.

{\microtypecontext{expansion=bib}%
\IEEEtriggeratref{73}%
\bibliographystyle{IEEEtran}
\bibliography{reference}}

\end{document}